\pdfoutput=1
\documentclass{article}
\usepackage[T1]{fontenc}
\usepackage{iclr2026_conference,times}
\usepackage{algorithm,algorithmic}
\usepackage{amsmath,amssymb,booktabs,graphicx,microtype,xcolor,hyperref}
\hypersetup{hidelinks,pdfauthor={Pranaya Jajoo, Harshit Sikchi},
  pdftitle={Neural Transition Stitching: Offline RL Without Deep Value Functions},
  pdfkeywords={Neural Transition Stitching, NTS, offline reinforcement learning, goal-conditioned control, OGBench}}
\makeatletter
\let\inputtable\@@input
\makeatother
\newtheorem{theorem}{Theorem}
\newcommand{\ind}{\mathbf{1}}
\newcommand{\argmax}{\mathop{\rm arg\,max}}

\iclrfinalcopy
\title{Neural Transition Stitching:\\ Offline RL Without Deep Value Functions}
\author{Pranaya Jajoo$^{1,2}$\qquad Harshit Sikchi$^{3}$\\[2pt]
{\small $^{1}$ Department of Computing Science, University of Alberta, Canada}\\
{\small $^{2}$ Alberta Machine Intelligence Institute (Amii)}\\
{\small $^{3}$ The University of Texas at Austin}}
\newcommand{\fig}[1]{\centering\includegraphics[width=\linewidth]{figures/#1.pdf}}
\newcommand{\E}{\mathbb{E}}
\newcommand{\R}{\mathbb{R}}
\newcommand{\pp}[1]{\par\smallskip\noindent\textbf{#1}\enspace}
\newcommand{\tspace}{\vspace{5pt}}
\newcommand{\clip}{\operatorname{clip}}
\newcommand{\softmax}{\operatorname{softmax}}
\newcommand{\softplus}{\operatorname{softplus}}
\newcommand{\sg}{\operatorname{sg}}
\newcommand{\tabstart}{\centering\small\tspace\setlength{\tabcolsep}{3pt}}
\begin{document}
\raggedbottom
\maketitle
\lhead{Neural Transition Stitching}\rhead{}
\lfoot{\small\itshape Preprint}\cfoot{\thepage}\rfoot{}

\begin{abstract}
An offline agent may have seen every step needed to reach a goal without ever seeing those steps in sequence. A goal-conditioned policy can stitch these steps together by reaching one subgoal after another. A subgoal is often a complete observation, even when only part of it matters for the next step. For a robot moving a cube, the subgoal needs to specify a target position for the cube. If it also fixes the gripper's position, the robot may have to reproduce an incidental detail of the demonstration. We introduce Neural Transition Stitching (NTS), a method for learning which observation coordinates to specify together in a subgoal. We call each such group a \emph{slot}. We train a policy to predict actions from the current observation and a subgoal, then read the slots from its weights. The policy sees the full observation, including coordinates we omit from the subgoal. We then freeze the policy, discretize the slots and join transitions from different trajectories in a finite graph. We solve a Bellman equation on this graph to select subgoals. No network is trained on Bellman targets. Across 47 state-based OGBench datasets, NTS averages 73.0\% success and exceeds every published mean we compare with on 24 datasets. On the four datasets with three or four cubes, NTS averages 69.9\% success. None of the published baselines exceeds 17\% on any of the four. NTS trails recent graph planners in many mazes, especially those with random teleporters. On 50 tasks specified by scalar rewards, we reuse the same slots and policies. Planning for return succeeds in 80.5\% of episodes and inferring a single goal from rewards succeeds in 82.0\%, compared with 60.3\% for Flow Actor-Critic, the highest of the three published means we compare with. This paper is a proof of concept that carefully learned features with strong inductive biases can outperform deep RL methods on many offline tasks, and it motivates rethinking how such features are learned.
\end{abstract}

\section{Introduction}
Offline reinforcement learning (RL) aims to learn useful behavior from logged experience without further interaction. In the goal-conditioned setting \citep{kaelbling,uvfa}, an agent must reach any goal specified by an observation, using only trajectories that were collected for other purposes \citep{actionable}. A dataset may contain every step needed to reach a goal and still contain no trajectory that performs those steps in order. The agent must then stitch together parts of different trajectories \citep{iql}.

Many offline methods stitch by learning a value function, which passes information between trajectories that visit similar states \citep{iql,hiql}. Training this function requires regressing on Bellman targets that contain the network's own predictions. Combined with function approximation and off-policy data, these targets can propagate errors and destabilize learning \citep{baird,bear}. A natural alternative is to plan over the transitions in the dataset and to train only a policy that reaches each subgoal of the plan. For this to work, the planner and the policy must agree on what a subgoal specifies. A subgoal can be a complete state from the data \citep{hiql}, or only a part of the state, such as an object's position \citep{her}. The second choice requires knowing which part matters.

\begin{figure}[t]
\fig{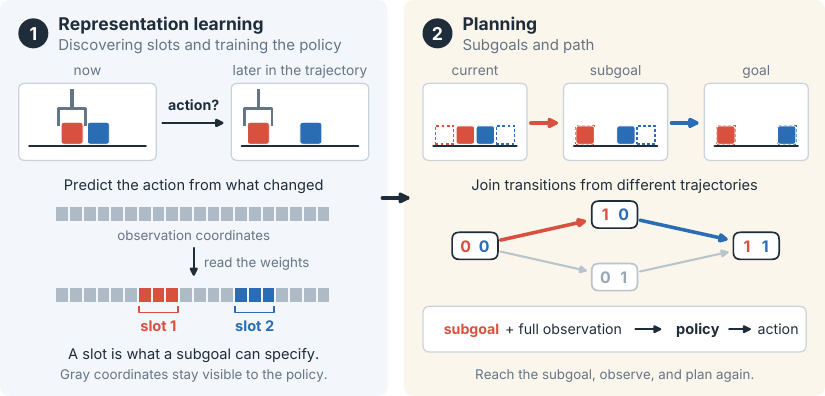}
\caption{\textbf{The two stages of NTS} (schematic). Stage 1 predicts the action that led from one observation to a later one. The weights of the predictor reveal which coordinates form a slot, here the positions of the two cubes, and which should be left out of subgoals. Stage 2 uses the same slots to connect transitions from different trajectories. It finds a path to the goal and gives the policy one subgoal at a time.}
\label{fig:overview}
\end{figure}

Consider the planning example in Figure~\ref{fig:overview} (right). The red and blue cubes start next to each other, and the goal is to have the red cube on the left and the blue cube on the right. The offline data contains no trajectory that moves both cubes. In one trajectory, the robot starts from this initial state and pushes the red cube to the left. In another, it starts from the same state and pushes the blue cube to the right. Suppose the robot has already moved the red cube and now takes the final state of the second trajectory as its subgoal. In that state the red cube is still in its initial position, so the robot may undo the first push. The subgoal should specify only where the blue cube should go, and leave the red cube and the gripper unconstrained. What a subgoal specifies thus determines whether the robot can combine the two trajectories or needs a demonstration of the complete task. However, the dataset records the positions of the gripper and both cubes together, with no indication of which positions to include in a subgoal.

We learn this distinction by predicting actions. When the behavior policy takes different actions in similar states, the changes that follow help explain which action it took. We use the weights of the action predictor to group coordinates that play the same role in a subgoal. We call these groups \emph{slots}. A subgoal can specify the coordinates in a slot together or leave all of them free.

Neural Transition Stitching (NTS) has two stages (Figure~\ref{fig:overview}). In the first stage, we use a single action prediction loss to learn the slots and train a subgoal-conditioned policy by imitation. The policy observes the full state and tries to reach target values for one or more slots. Once training ends, we freeze the slots and the policy. In the second stage, we discretize each slot and connect transitions from different trajectories whenever the outcome of one satisfies the preconditions of the next. To find a path to a goal, we solve a linear Bellman equation on the resulting graph and move to the successor with the highest value. We call this planner \emph{successor routing}. We never use these values as targets for training the policy.

Because the slots and policy do not depend on how we specify the task, we can reuse both when the agent receives no goal. In this setting, the dataset gives a scalar reward for each transition. We either estimate rewards for the latent states and plan for return, or infer a single goal from the highest-reward observations. Only the planner changes.

We view NTS as a proof of concept. With strong assumptions about the features, a policy trained by imitation and a graph planner can outperform deep RL methods on many offline tasks. We restrict each slot to a subset of the original coordinates. For every coordinate we score both assignment to a slot and omission, and we use the same slots for the policy and the planner. This makes it possible to inspect which subgoals the policy can express. For example, if two buttons share a slot with only two clusters, the planner cannot set their values independently.
\begin{enumerate}\setlength{\itemsep}{0pt}\setlength{\parskip}{1pt}\setlength{\topsep}{0pt}
\item We learn slots from the weights of an action predictor and train a subgoal-conditioned policy with the same action loss. Training requires no rewards, object labels or Bellman targets (Section~\ref{sec:slots}).
\item We build a graph from these slots and prove that, with exact values, the planner finds a path whenever the graph connects the start to the goal (Section~\ref{sec:planning}). We also show when one example of a goal is enough to choose the next transition (Section~\ref{sec:onegoal}).
\item Across 47 state-based OGBench datasets \citep{og}, NTS averages 73.0\% success and exceeds every published mean we compare with on 24 datasets. It trails other graph planners in mazes with random teleporters (Section~\ref{sec:published}).
\item On 50 tasks specified by scalar rewards, planning for return succeeds in 80.5\% of episodes. We compare it with inferring a single goal and examine when the two planners differ in success and return (Section~\ref{sec:reward}).
\item We examine which transitions the slots add to the data (Section~\ref{sec:puzzle}), how early the slots are determined (Section~\ref{sec:stability}), and where the method fails (Section~\ref{sec:failures}).
\end{enumerate}

\section{Related Work}
\pp{Offline goal-conditioned RL.}
Goal-conditioned supervised learning trains a policy on the outcomes that actions in the dataset achieved \citep{gcsl}. Implicit Q-learning estimates values from offline transitions and extracts a policy by weighted imitation \citep{iql}, and HIQL uses a goal-conditioned value function to train a hierarchy of policies \citep{hiql}. Flow Q-Learning addresses offline RL with rewards by training a critic and a one-step policy that stays close to a flow model of the behavior policy \citep{fql}. More recent methods represent the critic itself as a flow, as in floq \citep{floq}, or use the flow model of the behavior policy to penalize the critic on actions that are unlikely in the data, as in Flow Actor-Critic \citep{fac}. In NTS, the policy is trained by regression on actions, and values enter only when the planner selects a path on a fixed graph.

\pp{Planning over offline experience.}
Search over states in a replay buffer connects distant observations through nearby ones \citep{sorb}. Recent methods apply this idea to offline data using distances derived from a trained value function \citep{ttgs}, a learned temporal distance \citep{gas}, or edge costs that account for the possible outcomes of a stochastic transition \citep{bgp}. In NTS, a node is a tuple of discretized slots, and a transition changes some of them. The same transition can therefore be reused when the remaining slots differ.

\pp{Factored models.}
Classical planners represent an action by its preconditions and effects \citep{strips}. Locally factored dynamics allow parts of observed transitions to be recombined into new training data \citep{coda}. Interactions between factors have been used to discover skills \citep{coins,skild} and to select goals for hindsight relabeling \citep{ncii}, and \citet{chuckthesis} connects the factorization of the state to what an agent can control. These skill discovery and relabeling methods assume a factored state. NTS uses a similar structure for planning, and learns the factors themselves from continuous observations and actions.

\pp{Representations from actions.}
Inverse models use action prediction to learn features that are sensitive to control \citep{pathak,acstate}. Regularized latent dynamics prediction learns representations by predicting future features while encouraging diversity \citep{rldp,jajoothesis}. We address a narrower question, namely which observation coordinates should form a slot that a planner can use in a subgoal. In object-centric learning, a slot is instead a vector that can bind to any object in the input \citep{slotattention}.

\section{Background}\label{sec:background}
\pp{Problem setting.}
We consider an offline dataset of trajectories that contain observations $o_t\in\R^d$ and actions $a_t\in\R^p$ collected by an unknown behavior policy. The data does not include any object or reward labels. In \emph{goal-conditioned} tasks, the agent receives a goal observation $o^\star$ at test time and acts until it succeeds or reaches a time limit. In \emph{reward-based} tasks, the dataset additionally contains a scalar reward for each transition, and the agent maximizes the cumulative reward without being given a goal. We develop the method for goals and extend it to rewards in Section~\ref{sec:rewardplan}. We standardize each coordinate with the mean and standard deviation of the dataset, and write $x_t$ for the standardized $o_t$.

\pp{Terminology.}
A \emph{slot} $\mathcal S_k\subseteq\{1,\dots,d\}$ is a group of observation coordinates, such as the three coordinates of a cube's position. Slots are disjoint, and a coordinate that belongs to none of them is \emph{omitted}. The \emph{state representation} $z=(z^1,\dots,z^n)$ collects the values $z^k=x_{\mathcal S_k}$ of all $n$ slots. A \emph{latent state} $q=(q_1,\dots,q_n)$ is its discretized version, in which $q_k$ is the index of a cluster of values of slot $k$. A \emph{subgoal} specifies target values for some slots and leaves the rest of the observation unconstrained. A \emph{path} is a sequence of latent states that ends at the goal.

\pp{Values on a finite graph.}
Let $P$ be the transition matrix of a Markov chain on a finite set of latent states, where each row sums to one or, for states without outgoing transitions, to zero. For a goal state $g$ and a discount $\gamma<1$, let $V_g(q)$ be the expected discounted number of visits to $g$ when the chain starts in $q$. Collecting these values for all possible starting states gives the vector
\begin{equation}
 V_g=\sum_{k=0}^{\infty}\gamma^kP^k\mathbf 1_g=(I-\gamma P)^{-1}\mathbf 1_g ,
 \label{eq:succ}
\end{equation}
where $\mathbf 1_g$ is one at $g$ and zero elsewhere. This is a column of the successor representation \citep{dayan}, and it satisfies the Bellman equation $V_g=\mathbf 1_g+\gamma PV_g$. \citet{sikchithesis} develops RL algorithms in terms of such visitation distributions. When $P$ is known the equation is linear, so we can solve it without function approximation. The choice of latent states determines whether the solution helps. If the states are too fine, trajectories rarely intersect. If they are too coarse, the planner can lose distinctions the task requires. The policy must also be able to execute the transitions between states.

\pp{Overview of the method.}
In Stage 1 (Section~\ref{sec:slots}), we learn the slots and the policy by predicting the actions in the dataset. In Stage 2 (Section~\ref{sec:planning}), we freeze both, count transitions between latent states and plan for a goal or for reward. The slots define both the subgoals we give the policy and the latent states we use for planning. Appendix~\ref{app:alg} gives the complete algorithm.

\section{Stage 1 (Representation Learning): Discovering Slots}\label{sec:slots}
We need to decide which coordinates belong in a subgoal before we have a plan. We train a policy to predict an action given a subgoal, then read the slots from the weights of a layer we add to the policy for this purpose.

\subsection{Learning a subgoal-conditioned policy}\label{sec:policy}
The policy receives the current observation and a subgoal, and outputs an action that makes progress toward the subgoal. We represent a subgoal by a binary mask $m\in\{0,1\}^d$, which selects the coordinates to specify, and a target $x^+\in\R^d$, which gives the values they should take. To move a cube, for example, the mask selects the three coordinates of its position and the target gives the new position. Coordinates with $m_i=0$ are unconstrained. They still influence the action through the current observation. The mask is necessary because a zero in the masked target could otherwise mean either an average value or no constraint.

We obtain targets by relabeling. For an observation $x_t$, the target $x_t^+$ is a later observation from the same trajectory, so the action $a_t$ is an example of how to begin moving toward it. The change that the subgoal asks for is the difference between the target and the current observation, restricted to the coordinates in the subgoal and normalized,
\begin{equation}
 w_t=\frac{m_t\odot(x_t^+-x_t)}{\max\big(r,\;\|m_t\odot(x_t^+-x_t)\|_2\big)} .
 \label{eq:change}
\end{equation}
The normalization keeps the direction of the change and bounds its length by one, and the floor $r$ prevents very small changes from being amplified. The distance to the target remains available to the policy through $x_t$ and $x_t^+$. The policy $\pi_\theta$ minimizes the behavior cloning loss
\begin{equation}
 \mathcal L=\frac{1}{|\mathcal B|\,p}\sum_{t\in\mathcal B}\big\|\pi_\theta(x_t,\,m_t,\,m_t\odot x_t^+,\,w_t)-a_t\big\|_2^2
 \label{eq:loss}
\end{equation}
over minibatches $\mathcal B$. This is the only loss used to train neural networks in NTS. Predicting actions, as opposed to future observations, rewards the network for using a change that explains what the behavior policy did, even if that change is a small part of the total variation in the observation.

\begin{figure}[t]
\fig{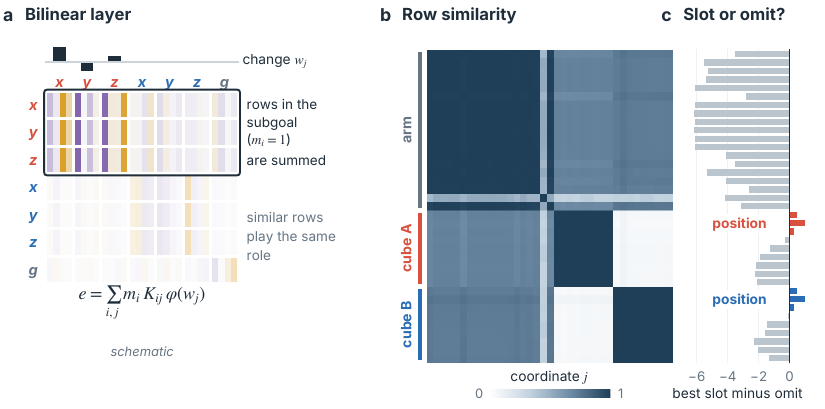}
\caption{\textbf{Discovering slots.} (a) Schematic of the bilinear layer for two cubes with coordinates $x,y,z$ and a gripper $g$. The mask selects rows of the table and the change weights its columns. Here the subgoal is the position of cube A. (b) Similarity between the rows learned by one model on Cube Double Play. Each cube forms a block that contains its position and its orientation. (c) Score of the best slot minus the score for omission, for the same rows. Only the three position coordinates of each cube win against omission, and they form two slots.}
\label{fig:slots}
\end{figure}

\pp{A layer that can be inspected.}
We would like to know which coordinates play the same role in a subgoal, as the three coordinates of a cube's position do. The policy can use this structure to predict actions, but we cannot easily read it from a standard network, whose hidden layers mix all coordinates. We therefore add one layer that keeps separate weights $K_{ij}$ for every pair of coordinates. When the subgoal includes coordinate $i$, these weights determine how a change in coordinate $j$ affects the action prediction through this layer. We sum the weights over the coordinates selected by the subgoal mask and apply them to the change,
\begin{equation}
 e=\sum_{i=1}^{d}\sum_{j=1}^{d}m_i\,K_{ij}\,\varphi(w_j)\in\R^H,\qquad
 K_{ij}\in\R^{H\times2},\qquad
 \varphi(w_j)=\begin{bmatrix}w_j\\|w_j|\end{bmatrix}.
 \label{eq:layer}
\end{equation}
Here $w_j$ is entry $j$ of the change $w_t$. The first column of $K_{ij}$ describes the effect of the direction of the change, and the second the effect of its magnitude. The output $e$ is a vector of $H=\max(16,p)$ values, and we add $\tanh(e)$ to $H$ units of the last hidden layer of the policy. The layer is bilinear in $m$ and $\varphi(w)$ (Figure~\ref{fig:slots}a). Like attention, it relates every pair of coordinates, but its weights do not depend on the input, so there is a single table to inspect.

\subsection{Assigning coordinates to slots}\label{sec:assign}
Row $i$ of the table, which collects $K_{i1},\dots,K_{id}$, describes how including coordinate $i$ in the subgoal changes the response of the policy to every possible change. Column $j$ describes how a change in coordinate $j$ matters across subgoals. We use the rows to decide which coordinates belong together, and the columns to decide which ones matter.

\pp{Which coordinates belong together?}
Suppose that two coordinates $i$ and $i'$ always enter the subgoal together. In Eq.~\eqref{eq:layer} they are then interchangeable, and the gradients that reach their rows through this layer are equal. The rows start at zero, so they remain similar during training. Coordinates that enter different subgoals receive different gradients, and their rows diverge. The similarity between rows therefore indicates whether two coordinates play the same role. On Cube Double Play, rows within a cube have a cosine similarity above 0.99, and rows of different cubes below 0.09 (Figure~\ref{fig:slots}b). Since the argument holds for any prediction target, row similarity largely reflects which coordinates change together. The actions matter for coordinates that change together only some of the time, and for the comparison with omission below.

Individual rows are noisy estimates, so we first average each row with the rows most similar to it. Let $\hat k_i$ be row $i$, flattened and scaled to unit length, and let $h_j\leq0$ be the logarithm of the norm of column $j$ relative to the largest column norm. With learned scalars $\tau$ and $b$, we define
\begin{equation}
 A_{ij}=\softmax_j\!\big(\tau\,\hat k_i^\top\hat k_j+b\,h_j\big),\qquad
 \bar k_i=\sum_{j=1}^dA_{ij}\hat k_j,\qquad
 S_{ij}=\frac{\bar k_i^\top\bar k_j}{\|\bar k_i\|_2\|\bar k_j\|_2}.
 \label{eq:similar}
\end{equation}
The score for placing coordinate $i$ in the slot labeled $j$ is then
\begin{equation}
 L_{ij}=h_i+\tau(S_{ij}-1)+b\,h_j .
 \label{eq:score}
\end{equation}
There is one candidate label per coordinate, and two coordinates form a slot if they choose the same label. The second term asks for a label with a similar row. The third favors labels with a strong column, so that all coordinates of an object tend to agree on the same one. In Figure~\ref{fig:slots}, for example, all nine coordinates of cube A prefer label 20 to the other labels.

\pp{Omitting coordinates.}
Row similarity alone can group a cube's orientation with its position because the cube often rotates as it moves. On Cube Double Play, the cosine similarity between the rows for coordinates 19 and 22 is 0.997. Coordinate 19 describes the cube's position and coordinate 22 its orientation. A subgoal that specified both would ask the policy to reproduce an incidental rotation. To decide whether to include a coordinate in a subgoal, we compare its best slot score with a competing score $L_{i\bot}$ for being omitted. Two properties make omission more likely. The first is a weak column, because $h_i$ in Eq.~\eqref{eq:score} lowers all slot scores of coordinate $i$ together. The second is that changes in the coordinate are less informative about direction than those of related coordinates. A contact sensor, for example, can reveal that an object was pushed without revealing where. We measure this from the two parts of $\varphi$ in Eq.~\eqref{eq:layer}, and Appendix~\ref{app:score} gives the exact expression. Each coordinate takes the option with the highest of its $d+1$ scores,
\begin{equation}
 \nu(i)=\argmax_{j\in\{1,\dots,d,\bot\}}L_{ij},
 \label{eq:assign}
\end{equation}
and coordinates with the same label $\nu(i)\neq\bot$ form a slot. The number of slots and their sizes follow from the data. In Figure~\ref{fig:slots}c, six of the 37 coordinates are retained and form two slots, the positions of the two cubes. The representation keeps the measurements themselves, $z^k=x_{\mathcal S_k}$. NTS thus learns which coordinates to keep and which to combine, and leaves their values unchanged.

\subsection{Learning slots and policy together}\label{sec:train}
The slots determine which subgoals the policy sees, and the policy's weights determine the slots. At the start of training, all entries of $K$ are zero. A discrete assignment would then omit every coordinate and leave the policy with an empty subgoal. The resulting empty mask would give the bilinear layer in Eq.~\eqref{eq:layer} no gradient. We start with soft assignments so that the layer can learn which coordinates to group. We then switch to discrete slots.

\pp{Warm-up with soft subgoals.}
During the first 256 updates, every coordinate that moves enters the subgoal. The mask $\tilde m_i\in[0,1)$ grows with the size of the change in coordinate $i$, and is averaged with the masks of the coordinates that currently share its tentative slot. The second part lets coordinates of the same object enter together even if only one of them moves. The first part does not depend on the slots, which gives $K$ a gradient before any slot has formed.

Some coordinates change only briefly. The joint angles of a walking ant, for example, swing back and forth while its body keeps advancing. A single future observation does not separate the two. During warm-up we therefore take two future observations from the same trajectory, one to four steps apart, and let the target be a learned weighted average of the two. A coordinate whose value tends to differ between them is a poor target, because the value to aim for depends on the exact moment at which we look. The bilinear layer uses a modified change $\tilde w_t$, which gives such coordinates less weight and divides each change by its typical size (Appendix~\ref{app:training}).

\pp{Training on discrete subgoals.}
The remaining 199,744 updates train the policy on the kind of subgoals that the planner will select. Each coordinate now takes its winning option in Eq.~\eqref{eq:assign}, and straight-through gradients \citep{gumbel} pass from the subgoal mask to the scores (Appendix~\ref{app:score}). The target is a single later observation. For each training example, we find the retained coordinates whose change is at least 75\% of the largest, and the subgoal contains every slot that includes one of them, with all of its coordinates. Suppose that two cubes move by 0.80 and 0.12 standard deviations. The threshold is then 0.60, so the subgoal specifies the complete position of the first cube, even if it moved along only one axis. The second cube is not part of the subgoal but remains visible to the policy.

We set the lag between the current observation and its target using the typical step size of the retained coordinates. We apply the same rule to every dataset (Appendix~\ref{app:graph}). At each update we recompute the slots and train the policy on the resulting subgoals. This keeps the subgoals we use in training consistent with the current slot assignments.

\section{Stage 2 (Planning): Subgoals and Path}\label{sec:planning}
To reach a distant goal, the policy may need several nearby subgoals. We freeze the slots and the policy, build a graph of latent states from the dataset and choose a path to the goal. We give the policy one subgoal at a time.

\begin{figure}[t]
\fig{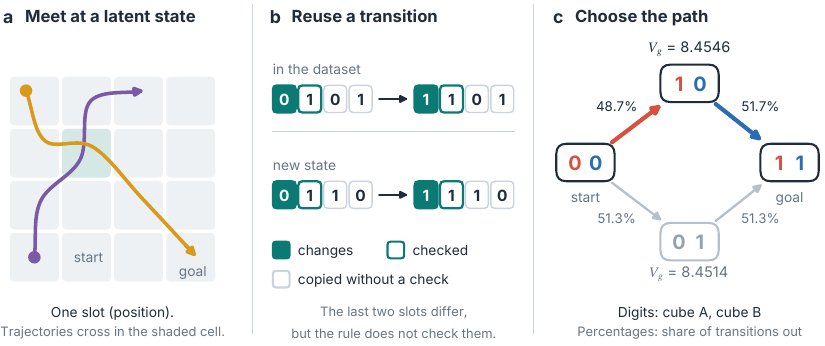}
\caption{\textbf{From slots to a path.} (a, schematic) With a single slot, such as the position in a maze, two trajectories can be joined where they pass through the same latent state. (b, schematic) With several slots, a transition can also be reused in a state where it was never observed, as long as the slots it checks agree. (c) The graph learned on Cube Double Play. Going from 00 to 11, the planner compares the values $V_g$ of the two possible next states and moves cube A first. Reverse transitions are included in the computation and omitted from the drawing.}
\label{fig:planning}
\end{figure}

\subsection{Latent states and transitions}\label{sec:rules}
\pp{Latent states.}
We cluster the values of each slot in the dataset. We use up to 224 clusters per slot in environments with small steps and up to two otherwise. For each observation, we let the latent state $q$ record the index of the nearest cluster center for each slot. A combination of indices need not have occurred in the dataset. Latent states are used only for planning, and the policy continues to observe continuous values.

\pp{Transitions.}
Each short window of a trajectory provides an example of a transition between latent states. Let $C$ be the set of slots that changed most, according to the same 75\% rule used in training. We would like to reuse the transition from other latent states, but its outcome may depend on slots that did not change. A drawer may need to be open before an object can be placed inside it. We therefore associate each transition with a set $B\supseteq C$ of slots to check. Starting from $B=C$, we add slots in decreasing order of how much their distribution before changes to $C$ differs from their distribution overall, as long as $B$ has at most 32 joint values. Outcomes with enough support define transition rules of the form
\begin{equation}
 q_B=b\quad\Longrightarrow\quad q'_C=c,\qquad q'_{\bar C}=q_{\bar C},
 \label{eq:rule}
\end{equation}
where $\bar C$ contains the slots outside $C$, whose values are copied.

This allows two kinds of stitching (Figure~\ref{fig:planning}). Transitions from different trajectories can meet at a shared latent state, and a transition can be reused when only the slots outside $B$ differ. The second kind relies on a stronger assumption, namely that the effect of the transition does not depend on the slots it leaves unchecked, and that the policy leaves them undisturbed. With two clusters per slot, $B$ contains every slot if there are five or fewer. When there are more, some must be left out, and a missing precondition can create a transition that does not exist in the environment.

\subsection{Choosing a path}\label{sec:path}
The most frequent transition tells us what the behavior policy usually did, even if it took the agent away from the goal. The shortest path may depend on a transition that rarely succeeds. We rank each possible successor by how quickly and how reliably the behavior in the dataset reaches the goal from that state.

We define a Markov chain that applies the available rules in each latent state in proportion to their counts, and let $P$ be its transition matrix. The planner solves Eq.~\eqref{eq:succ} with $\gamma=0.97$ for the latent state $g$ of the goal, and acts greedily with respect to the resulting values,
\begin{equation}
 q_{\mathrm{next}}=\argmax_{j:\,P_{qj}>0}V_g(j).
 \label{eq:route}
\end{equation}
We call this planner \emph{successor routing} because it routes the agent by comparing entries of one column of the successor representation.

To interpret this choice, let $\tau_g$ be the first time at which the chain visits $g$. All visits to $g$ occur at or after $\tau_g$, and the expected discounted number of visits from that time onward is $V_g(g)$, whatever the path that led there. Hence
\begin{equation}
 \frac{V_g(q)}{V_g(g)}=\E_q\!\left[\gamma^{\tau_g}\ind\{\tau_g<\infty\}\right],
 \label{eq:first}
\end{equation}
which is large when the chain reaches the goal soon and with high probability. In Figure~\ref{fig:planning}c, the dataset contains 11,086 transitions from 00 to 01 and 10,540 to 10. However, 51.7\% of the transitions out of 10 lead to the goal, compared with 51.3\% of those out of 01, and the planner selects 10. The margin is small here because the two cubes play symmetric roles.

\pp{The path reaches the goal.}
In any latent state $q\neq g$ with $V_g(q)>0$, the best successor has value at least the average over successors,
\begin{equation}
 V_g(q_{\mathrm{next}})\geq(PV_g)(q)=V_g(q)/\gamma>V_g(q).
 \label{eq:progress}
\end{equation}
With exact values, each step strictly increases the value, so the path cannot revisit a state. Since the graph is finite, the path must end at $g$. This guarantee applies only to the graph. The policy may miss a subgoal, and the agent cannot choose the outcome of a stochastic transition.

\subsection{When does one goal example suffice?}\label{sec:onegoal}
A goal observation may show only one of several acceptable outcomes. A robot asked to reach a doorway, for instance, could stop on either side of it. If the two sides belong to different latent states, a plan for one of them may begin with the wrong transition for the other. We now ask when the next transition is the same for every acceptable outcome.

Let $A$ be a nonempty set of acceptable latent states, and let $\tau_A$ be the first time at which the chain visits any of them. We extend Eq.~\eqref{eq:first} from a single goal to this set by defining
\begin{equation}
 h_A(q)=\E_q\!\left[\gamma^{\tau_A}\ind\{\tau_A<\infty\}\right].
 \label{eq:set}
\end{equation}
For a single goal, $h_{\{g\}}=V_g/V_g(g)$, so ranking successors by $h_{\{g\}}$ gives successor routing.

\noindent\begin{minipage}{\linewidth}\setlength{\parskip}{5.5pt}
\begin{theorem}[Agreement of next states]\label{thm:one}
Let $P$ be the transition matrix of a finite graph, with nonnegative entries and row sums at most one, and let $0<\gamma<1$. Let $G$ be a nonempty set of latent states, and let $q\notin G$ be a latent state from which every $g\in G$ can be reached. Break ties in a fixed order. The following statements are equivalent.
\begin{enumerate}\setlength{\itemsep}{0pt}\setlength{\parskip}{0pt}\setlength{\parsep}{0pt}\vspace{-4pt}
\item Successor routing chooses the same $q_{\mathrm{next}}$ from $q$ for every single goal $g\in G$.
\item Ranking the successors of $q$ by $h_A$ chooses this $q_{\mathrm{next}}$ for every nonempty subset $A\subseteq G$.
\end{enumerate}
\end{theorem}
\end{minipage}\par\medskip

Appendix~\ref{app:onegoal} gives the proof. If both sides of the doorway are best reached by turning left, turning left is also best when either side is acceptable, and one example is enough to choose the turn. If the two sides favor different turns, one example cannot settle the choice. The theorem concerns only the next latent state on a fixed graph. The examples may disagree at a later state, and the policy may fail to reach the state that the planner chooses.

\subsection{Executing subgoals}\label{sec:execute}
The planner converts the first transition of the path into a subgoal with continuous target values for the slots in $C$. Intermediate subgoals use the cluster center of the next latent state, and the last one uses the exact goal values. If the first two transitions change the same slots in a consistent direction, they are merged into one subgoal. The policy then acts on every new observation until the subgoal is reached or its time limit expires, after which the planner observes the new state and plans again. If no path exists, or if the current latent state already equals $g$, the subgoal is the goal value of the slot with the largest error. Appendix~\ref{app:graph} gives the thresholds and time limits.

\subsection{Planning from rewards}\label{sec:rewardplan}
In reward-based tasks, the dataset gives a scalar reward for each transition. The agent receives no goal observation. We keep the slots, policy and graph fixed and compare two ways to use the rewards. One planner estimates the reward of each latent state and plans for return. The other infers a single goal and uses successor routing, as in the goal-conditioned setting.

\pp{Planning for return.}
We first need the reward of each latent state, including combinations of slot values that never occurred together. We therefore fit an additive model to the rewards in the dataset by ridge regression,
\begin{equation}
 \hat r(q)=\beta_0+\sum_{k=1}^{n}\beta_{k,q_k},
 \label{eq:rewardfit}
\end{equation}
with one coefficient for each cluster of each slot. The planner may then either follow a transition or stay where it is. Let $\mathcal N(q)$ contain $q$ and all latent states that the rules reach from $q$ in one transition. The optimal values satisfy
\begin{equation}
 V^*(q)=\max_{q'\in\mathcal N(q)}\big\{\hat r(q')+\gamma V^*(q')\big\},
 \label{eq:rewardvalue}
\end{equation}
which we solve on the graph with the same $\gamma=0.97$. The planner follows the maximizing transitions until staying is optimal, and executes each one as in Section~\ref{sec:execute}. We call this variant \emph{NTS-R}. The discount counts transitions in the graph, which can take many environment steps or fail, so Eq.~\eqref{eq:rewardvalue} approximates the return that the policy obtains.

\pp{Inferring a goal.}
A simpler alternative is to turn the rewards into a goal. We average the observations with the highest reward in the dataset, treat the result as $o^\star$, and use successor routing (Section~\ref{sec:path}) without changes. We call this variant \emph{NTS-G}. It uses the same rewards, policy and graph as NTS-R. NTS-G ignores rewards along the way. Theorem~\ref{thm:one} describes when a single goal can stand in for a set of acceptable ones. It does not guarantee that NTS-G selects such a goal, because the average of several observations may fall in a latent state that is not acceptable. The planners may differ in both route and continuous target even if they stop in the same latent state.

\section{Experiments}\label{sec:results}
We compare NTS with published methods on goal-conditioned tasks and test the same policies on tasks specified by rewards. We then examine which transitions the slots add to the graph, when the slots form during training and how they can fail.

\pp{Setup.}
For goal-conditioned tasks, we train a separate model for each of the 47 state-based OGBench datasets \citep{og} with three random seeds. Each model is evaluated on five goals from 15 initial states, for 225 episodes per dataset and 10,575 in total. All models use the same loss, hyperparameters and rule for choosing a time scale, and receive no environment names or object labels. Training takes a median of 376 seconds per model on one GPU (Appendix~\ref{app:eval}).

\begin{table}[t]
\caption{\textbf{Success rate (\%) on all 47 state-based OGBench datasets.} We report the mean and standard deviation over three training seeds for NTS and published means for the other methods. Blank cells indicate results the cited study did not report. Following OGBench, we bold means that reach at least 95\% of the best mean in each row before rounding to integers. A plus sign denotes test-time graph search.}
\label{tab:matrix}
\centering\fontsize{7.8}{8.4}\selectfont
\vspace{3pt}
\setlength{\tabcolsep}{4pt}
\begin{tabular}{@{}ll*{6}{r}@{\hspace{8pt}}*{6}{r}@{\hspace{6pt}}r@{}}
\toprule
& & \multicolumn{6}{c}{OGBench baselines} & \multicolumn{6}{c}{Recent methods} & \\
\cmidrule(lr){3-8}\cmidrule(lr){9-14}
Environment & Dataset & \rotatebox{90}{GCBC} & \rotatebox{90}{GCIVL} & \rotatebox{90}{GCIQL} & \rotatebox{90}{QRL} & \rotatebox{90}{CRL} & \rotatebox{90}{HIQL} & \rotatebox{90}{HIQL$^+$} & \rotatebox{90}{SAW$^+$} & \rotatebox{90}{OTA$^+$} & \rotatebox{90}{GAS} & \rotatebox{90}{BGP} & \rotatebox{90}{CTA} & NTS\\
\midrule
\inputtable tables/matrix.tex
\bottomrule
\end{tabular}
\end{table}

\subsection{Comparison with published methods}\label{sec:published}
\begin{figure}[t]
\fig{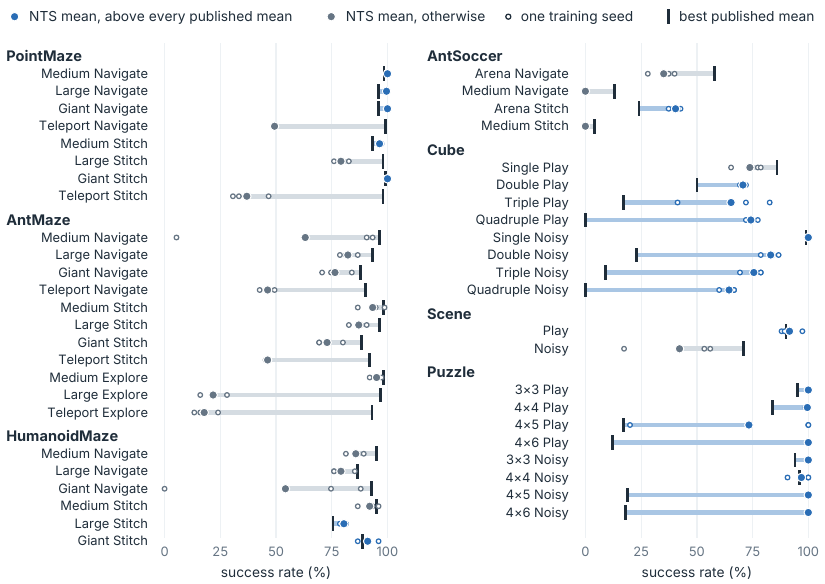}
\caption{\textbf{NTS and the best published mean on each dataset.} Each bar connects the two means and is blue when NTS scores higher. Open circles mark the three training seeds. Circles that coincide with the NTS mean are hidden behind it. The best published mean can come from a different method in each row.}
\label{fig:results}
\end{figure}

Table~\ref{tab:matrix} reports success rates on every dataset, and Figure~\ref{fig:results} shows NTS next to the best published mean. The recent methods are HIQL, SAW and OTA with test-time graph search \citep{ttgs}, Graph-Assisted Stitching (GAS) \citep{gas}, Branch-aware Graph Planning (BGP) \citep{bgp} and CTA \citep{cta}. Since they report results on different subsets, we compare averages over the datasets each method covers (Table~\ref{tab:overlap} in Appendix~\ref{app:external}). Training budgets and initial states differ across studies. For example, the OGBench baselines use one million training steps and eight seeds. We use 200,000 updates and three seeds. These comparisons indicate where each method performs well, but they cannot establish a ranking.

Across all 47 datasets, NTS averages 73.0\% success, compared with published averages of 31.5\% for HIQL and 23.8\% for GCIQL. NTS exceeds every published mean we compare with on 24 datasets and reaches at least 95\% of the best mean on 27. NTS gains the most on tasks that require the agent to manipulate several objects. On the four datasets with three or four cubes, NTS averages 69.9\% and no published mean exceeds 17\%. On the four puzzles with 20 or 24 buttons, NTS averages 93.3\% and no published mean exceeds 19\%.

\pp{High-dimensional control.}
On HumanoidMaze Giant Stitch, the policy controls 21 action dimensions from 69 observation coordinates, and NTS succeeds in 205 of 225 episodes (91.1\%). The best published mean is 88.8\%. Planning in a discrete graph can therefore be sufficient even when each transition requires coordinating many joints.

\pp{Mazes.}
On the 19 datasets evaluated by \citet{ttgs}, NTS averages 81.8\%, close to the 83.3\% of the strongest method with test-time graph search. GAS performs better than NTS on eight of the nine datasets that it reports, and BGP averages 87.2\% on 21 datasets where NTS averages 70.9\%. Most of this second gap comes from five mazes with teleporters that move the agent to a random location. On these, BGP averages 94.4\% and NTS 39.3\%. On the other 16, the averages are 84.9\% and 80.8\%. Successor routing (Eq.~\eqref{eq:route}) treats every observed outcome as a choice the agent can make. An agent that enters a random teleporter cannot choose where it lands.

\subsection{Offline RL with rewards}\label{sec:reward}
We evaluate the same policies without a goal observation on the 50 state-based single-task problems from OGBench used by \citet{fql}. There are five tasks for each of ten datasets. Each task labels the offline transitions with a scalar reward. Navigation and soccer tasks give $-1$ per step until success, and manipulation tasks give the negative number of components that are not yet in place. We take the three models trained for each dataset in Section~\ref{sec:published}, freeze the slots, policy and graph, and compare NTS-R and NTS-G on the same 50 initial states per task, for 7,500 episodes per variant. We report success and the undiscounted return of the episode, and compare success with the published results of Flow Q-Learning (FQL) \citep{fql}, floq \citep{floq} and Flow Actor-Critic (FAC) \citep{fac}.

\begin{table}[t]
\caption{\textbf{Offline RL with rewards.} Each row averages five tasks. Entries are means and standard deviations over training seeds, eight for FQL and FAC and three for NTS. For floq we show its default configuration, with three seeds and the spread as published. Higher is better for both metrics. The published methods report only success. Returns are not averaged across datasets because their scales differ. Table~\ref{tab:rewardfull} in Appendix~\ref{app:reward} gives all 50 tasks.}
\label{tab:reward}\tabstart\setlength{\tabcolsep}{2pt}\fontsize{8.5}{10}\selectfont
\begin{tabular*}{\linewidth}{@{\extracolsep{\fill}}lrrrrrrr@{}}
\toprule
& \multicolumn{5}{c}{Success (\%)} & \multicolumn{2}{c}{Episode return}\\
\cmidrule(lr){2-6}\cmidrule(l){7-8}
Dataset & FQL & floq & FAC & NTS-G & NTS-R & NTS-G & NTS-R\\
\midrule
\inputtable tables/reward-main.tex
\bottomrule
\end{tabular*}
\end{table}

\pp{Comparison with deep RL methods.}
NTS-R succeeds in 80.5\% of episodes and NTS-G in 82.0\%, compared with published means of 43.8\% for FQL, 56.3\% for floq and 60.3\% for FAC (Table~\ref{tab:reward}). Both variants have higher means than FAC on six of the ten datasets, and all three methods solve every episode on Puzzle $3\times3$. On AntMaze Large, AntSoccer Arena and Cube Single, FAC and floq have higher means than both variants. The largest gap is on AntSoccer Arena, where FAC reaches 67.7\% and NTS about 35\%. The published methods train a separate critic and policy for each task. We train one policy per dataset without rewards and use it for all five tasks. We did not rerun the published methods, and the studies differ in training budgets, evaluation schedules and initial states (Appendix~\ref{app:reward}).

\begin{figure}[t]
\fig{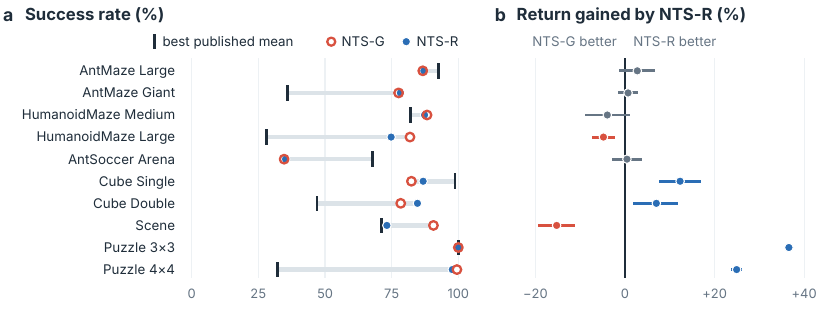}
\caption{\textbf{Success and return with scalar rewards.} (a) Mean success over the five tasks in each dataset. The best published mean is the highest of FQL, floq and FAC. (b) Mean episode return for NTS-R minus that for NTS-G on the same initial states, as a percentage of the magnitude of the NTS-G return. Positive values favor NTS-R. The paired 95\% intervals hold the trained models and tasks fixed.}
\label{fig:reward}
\end{figure}

\pp{Success and return can disagree.}
NTS-R obtains a higher mean return than NTS-G on seven datasets, although its mean success rate is slightly lower. The intervals favor NTS-R on both Cube and both Puzzle datasets, favor NTS-G on Scene and HumanoidMaze Large, and include zero on the other four (Figure~\ref{fig:reward}b). Puzzle $3\times3$ shows the difference most clearly. Both variants solve all 750 episodes in about 177 steps on average. The difference is how many buttons remain in the wrong state along the way. NTS-R averages 2.96 per step and NTS-G averages 4.69, for mean returns of $-525$ and $-828$, respectively.

\pp{When the reward model is wrong.}
A single task accounts for the gap in mean success. On the third Scene task, the reward model in Eq.~\eqref{eq:rewardfit} favors a different cluster for the cube's position than the one NTS-G infers from the highest-reward observations. This happens for all three seeds. NTS-R fails in all 150 episodes and NTS-G solves 130. On the other 49 tasks, NTS-R averages 82.1\% success and NTS-G 81.9\%. The graph also cannot distinguish observations in the same latent state, even when they receive different rewards. On Cube Double, the four latent states explain less than 1\% of the variance in reward. NTS-R still succeeds in 84.7\% of episodes, which suggests that finding the right arrangement of the cubes often suffices.

\subsection{Which transitions do the slots add to the data?}\label{sec:puzzle}
The rules in Eq.~\eqref{eq:rule} assume that a transition remains valid when the slots it does not check change. Puzzle allows us to see what this assumption adds, because the latent state is a complete board. Pressing a button flips several lights at once, and the goal is a configuration of all of them. On Puzzle $3\times3$ Play, all three models learn the same nine slots, with two coordinates and two clusters each, and the same graph. A rule checks five slots, so it applies to 16 boards. We enumerate every transition that the rules allow and check whether it occurs in the 30,867 windows from which the graph was built.

\begin{figure}[t]
\fig{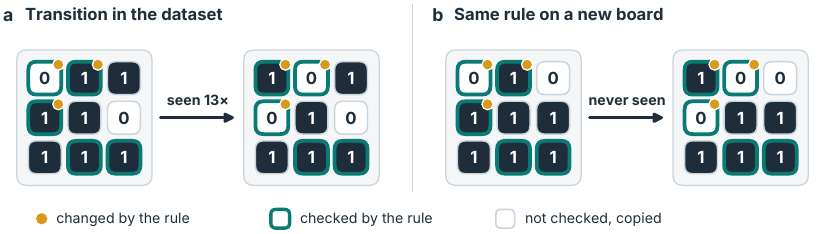}
\caption{\textbf{A learned rule on Puzzle $3\times3$ Play.} The rule changes three slots and checks two more. It was observed 122 times in total, including 13 times on the board in (a). Board (b) differs in two slots that the rule does not check, and the complete transition never occurs in the dataset. Digits denote the cluster index of each slot.}
\label{fig:puzzle}
\end{figure}

\pp{Small boards.}
The 288 rules define 4,608 transitions, of which 4,603 occur in the data. Figure~\ref{fig:puzzle} shows one of the five that do not. Removing these five leaves every pair of boards connected and lengthens the shortest path for only five of 261,632 pairs. NTS succeeds in all 225 episodes, but reuse contributes little to this result, because the dataset already covers nearly every transition.

\pp{Large boards.}
A $4\times6$ board has 24 binary slots and more than 16 million latent states. A rule that checks five slots leaves 19 unspecified, so it applies to 524,288 boards. The dataset need only contain examples of the rule on some of those boards. NTS solves all 450 episodes on the two $4\times6$ datasets, where the best published mean is 18\%. Reusing transitions may matter more on these boards, but the success rates alone cannot tell us how much it helps.

\pp{When reuse is possible.}
A rule can transfer to a different latent state only if it leaves some slots unchecked. With at most five binary slots, as in Cube Double, every rule checks all of them. The gripper position can still differ because we omit it. In a maze with a single position slot, we join trajectories where they pass through the same region.

\subsection{How early are the slots determined?}\label{sec:stability}
Warm-up lasts only 256 of the 200,000 updates. In 131 of 141 models, the slots we find at the end of warm-up match those at all four later checkpoints. For these models, most updates appear to improve the policy on subgoals whose form is already fixed.

The slot score in Eq.~\eqref{eq:score} and the omission score share twelve scalars across coordinates. We chose their initial values and let training adjust them. At the end of warm-up, we reset the scalars to their initial values while keeping the learned $K$. The slots changed in 28 of 141 models. In the other 113, the learned weights and our choice of initial values sufficed to recover the same slots. These initial values are part of the inductive bias of NTS.

\subsection{Where does the method fail?}\label{sec:failures}
\pp{Variation between training seeds.}
Across the 47 datasets, the standard deviation of mean success across seeds is 1.2 percentage points. On individual datasets the differences can be large (Figure~\ref{fig:results}). One model solves only 4 of 75 episodes on AntMaze Medium Navigate. Another solves none on HumanoidMaze Giant Navigate. The other models solve 56 to 70 episodes. The three models disagree on 883 of 3,525 combinations of dataset, goal and initial state.

\pp{Two buttons in one slot.}
On Puzzle $4\times5$ Play, two models solve every episode. The third merges the coordinates of two buttons into a single slot with two clusters. It succeeds in all 15 episodes of the first goal and in none of the other 60. A subgoal in this model cannot specify the two buttons independently. Since the policies also differ, this comparison is only suggestive.

\pp{Reaching the ball.}
In AntSoccer, a quadruped must move a ball to a goal. NTS averages 37.8\% success on the two Arena datasets and fails in all 450 episodes on Medium. A subgoal for the ball may give the ant too little guidance about how to approach it. Before the ant can push the ball, it may need a subgoal for its own position while the ball stays still. During a kick, the action tells us about both the ant and the ball. A predictor can use this correlation without learning to specify their positions separately.

\section{Limitations}
NTS uses a single training loss, but we choose the form and initial values of the scores, fix several thresholds and train in two phases. We also assume that the observation already contains coordinates suitable for subgoals. With images or coordinates that mix several objects, we would first have to learn what to track. A failed plan gives no feedback to the slots because gradients do not pass through graph construction.

The planner assumes that each transition preserves the values of all slots outside it. We rarely ask the policy to preserve them. When one cube moves and the other stays still, the subgoal usually leaves the second cube unconstrained. The policy learns to avoid it only to the extent that the behavior policy did. The planner also treats random outcomes as choices, which hurts performance in mazes with teleporters. The graph grows with the product of the cluster counts across slots.

In NTS-R, we assume that rewards are approximately additive across slots and constant within each cluster. On all 50 reward-based tasks, the reward is highest once the task is complete. These tasks tell us little about how either planner would perform if the agent had to collect rewards repeatedly in different places.

We compare complete systems, so we cannot tell how much the slots, the warm-up or the way we rank transitions contribute to performance.

\section{Conclusion}
On tasks with several cubes or many buttons, a policy trained to predict actions and a planner operating on the resulting slots outperformed the deep RL methods we compared with. We could also switch from goals to scalar rewards without retraining the policy. We view the success rates we obtained as a lower bound on what better features could achieve with the same policy architecture and planner. One open problem is to learn what to track when the observation does not already separate the objects into coordinates. Another is to learn subgoals for the actions that prepare an agent to move an object. In AntSoccer, for instance, the ant may need to reach a position from which it can kick the ball. A subgoal for the ball alone leaves that position unspecified.

\subsubsection*{Acknowledgments}
We used Claude (Anthropic) and ChatGPT (OpenAI) to help edit the manuscript and prepare its figures, and we take full responsibility for the content.

\bibliographystyle{iclr2026_conference}
{\raggedright\small\setlength{\bibsep}{2pt}\bibliography{references}}
\clearpage
\appendix
\noindent Appendix~\ref{app:alg} gives the complete algorithm. Appendices~\ref{app:training} and~\ref{app:score} describe how we train the policy and assign coordinates to slots. Appendix~\ref{app:graph} describes how we build the graph and plan on it, and Appendix~\ref{app:onegoal} proves Theorem~\ref{thm:one}. Appendix~\ref{app:eval} gives the evaluation protocol, uncertainty estimates and computational costs. Appendices~\ref{app:external} and~\ref{app:counts} report comparisons with published methods and success counts for each dataset. Appendix~\ref{app:checks} gives the repeated evaluation and the calculations for Figures~\ref{fig:planning} and~\ref{fig:puzzle}. Appendix~\ref{app:reward} covers the reward-based tasks and reports results for all 50 tasks.

\section{Algorithm}\label{app:alg}
We train a separate policy and learn a set of slots for each combination of dataset and training seed. We use the same hyperparameters on all datasets. Only the action loss updates the neural parameters. The graph is built once per model by counting transitions. A new goal changes only $g$ in Eq.~\eqref{eq:succ}. For reward-based tasks, line 21 is replaced by fitting $\hat r$ and solving Eq.~\eqref{eq:rewardvalue}, or by inferring $o^\star$ from the rewards, and stage 1 is unchanged.

\begin{algorithm}[H]
\caption{Neural Transition Stitching}
\label{alg:nts}
\small
\begin{algorithmic}[1]
\REQUIRE Offline trajectories $\{(o_t,a_t)\}$, goal observation $o^\star$ at test time, discount $\gamma=0.97$
\STATE \textbf{Stage 1. Representation learning: discovering slots}
\STATE Standardize observations, initialize the policy, the mixture network $f$ and the score parameters, set $K$ to zero
\FOR[warm-up with soft subgoals]{$t=1,\dots,256$}
\STATE Sample 2,048 observations with two futures each, and combine the futures into a target \hfill Eq.~\eqref{eq:blend}
\STATE Score all labels and omission, and form the soft mask $\tilde m$ and the change $\tilde w$ \hfill Eqs.~\eqref{eq:early}, \eqref{eq:pool}
\STATE Predict the dataset actions and update all parameters \hfill Eq.~\eqref{eq:loss}
\ENDFOR
\STATE Divide $K$ by its largest diagonal norm, discard $f$, and start a moving average of the policy
\FOR[training on discrete subgoals]{$t=1,\dots,199{,}744$}
\STATE Assign each coordinate to a slot or omit it \hfill Eq.~\eqref{eq:assign}
\IF{$(t-1)\bmod 50{,}000=0$}
\STATE Refresh the time scale and the cached pairs of current and target observations \hfill Appendix~\ref{app:graph}
\ENDIF
\STATE Sample 256 pairs, and form subgoals from the slots whose change is at least 75\% of the largest
\STATE Predict the dataset actions, and update the policy, $K$ and the score parameters \hfill Eq.~\eqref{eq:loss}
\STATE Every 16 updates, update the moving average of the policy
\ENDFOR
\STATE \textbf{Stage 2. Planning: subgoals and path}
\STATE Freeze the slots and the averaged policy, and fit cluster centers to each slot
\STATE Count transitions and their preconditions, and normalize them to obtain $P$ \hfill Eq.~\eqref{eq:rule}
\STATE Find the latent state $g$ of the goal and solve for $V_g$ \hfill Eq.~\eqref{eq:succ}
\WHILE{the episode is active}
\STATE Observe the current state and find its latent state $q$
\IF{$q=g$ or $V_g(q)=0$}
\STATE Set the subgoal to the goal value of the slot with the largest error
\ELSE
\STATE Set the subgoal from the successor of $q$ with the largest $V_g$, merging the next if aligned \hfill Eq.~\eqref{eq:route}
\ENDIF
\REPEAT
\STATE Act on the current observation and subgoal
\UNTIL{the subgoal is reached or expires, or the episode ends}
\ENDWHILE
\end{algorithmic}
\end{algorithm}

\section{Training the Policy}\label{app:training}
\pp{Architecture.}
We standardize each input coordinate using the mean and population standard deviation over all observations that have an action, and use a divisor of one if the standard deviation is below $10^{-10}$. The policy is a multilayer perceptron with three hidden layers of 256 ReLU units and a linear output layer followed by $\tanh$. Its input is the concatenation $[\,x,\,3m,\,\alpha\,m\odot x^+,\,5w\,]$, with all entries clipped to $[-10,10]$. Appendix~\ref{app:graph} specifies $\alpha$ and the floor $r$ of Eq.~\eqref{eq:change}, and both are one during warm-up. The output weights on the first $H=\max(16,p)$ units of the last hidden layer, which receive $\tanh(e)$, are initialized orthogonally with gain 0.25. The tensor $K$ has $2Hd^2$ entries and is initialized to zero.

\pp{Warm-up targets.}
We sample observations uniformly with replacement from the first 80,000 of the dataset, among those that have ten more steps available in the same trajectory and within this prefix. The lag of the first future is uniform on $\{1,\dots,6\}$, and the second future follows one to four steps later, also uniformly. The two are swapped with probability $1/2$. Let $x$ be the current observation and $u$ and $v$ the two futures, all standardized. A network $f$ that is shared across coordinates determines a mixture
\begin{equation}
 x^+_i=u_i+\lambda_i(v_i-u_i),\qquad
 \lambda_i=\sigma\big(f(x_i,v_i,u_i)-f(x_i,u_i,v_i)\big),
 \label{eq:blend}
\end{equation}
where $\sigma$ is the logistic function. Swapping the futures leaves $x^+$ unchanged. The network $f$ has three scalar inputs, 16 hidden $\tanh$ units, and one linear output without a bias.

\pp{Change and mask during warm-up.}
Let $\langle\cdot\rangle$ denote the mean over a batch, let $\delta=x^+-x$, and let $\ell_i=\omega^2(u_i-v_i)^2$ measure how much the two futures disagree. Each coordinate has a movement indicator $\mu_i$ and a change $\tilde w_i$,
\begin{equation}
 \mu_i=\frac{|\omega\delta_i|}{\sqrt{1+\omega^2\delta_i^2}},\qquad
 \tilde w_i=\frac{\exp(\beta_i-\max_j\beta_j)\tanh(\delta_i)}{\sqrt{\langle\delta_i^2\rangle+1/\max(c_0^2,10^{-6})}},\qquad
 \beta_i=-T\left\langle\frac{\ell_i}{1+\ell_i}\right\rangle .
 \label{eq:early}
\end{equation}
The numerator of $\tilde w_i$ favors coordinates whose two futures tend to agree, and the denominator limits the effect of their typical scale. We initialize $(\omega,T,c_0)=(48,10,4)$. Let $\tilde M_{ij}$ be the probability that coordinate $i$ takes label $j$ under a softmax over $2L_{i1},\dots,2L_{id},2L_{i\bot}$. The mask combines the movement of a coordinate with the average movement $\bar\mu_j$ of each tentative slot,
\begin{equation}
 \bar\mu_j=\frac{\sum_i\tilde M_{ij}\,\mu_i}{\max\big(10^{-12},\sum_i\tilde M_{ij}\big)},\qquad
 \tilde m_i=\frac{\mu_i+\sum_{j=1}^d\tilde M_{ij}\,\bar\mu_j}{1+\sum_{j=1}^d\tilde M_{ij}} .
 \label{eq:pool}
\end{equation}
The bilinear layer uses $\tilde m$ and $\tilde w$ in place of $m$ and $w$, and we subtract the batch mean of $e$ before applying $\tanh$. The other inputs of the policy use the individual masks $\mu$ in place of $m$.

\pp{Why the first update is informative.}
At $K=0$, every slot score is $-8$ and the score for omission is $-0.94-0.75/d+\log(2)/8$, so all coordinates would be omitted under a discrete assignment. With the soft mask, let $g_n$ be the gradient of the loss with respect to the centered output of the layer for example $n$. The gradient of the first column of $K_{ij}$ is
\begin{equation}
 \sum_n\big(g_n-\langle g\rangle\big)\,\tilde m_{ni}\,\tilde w_{nj},
 \label{eq:init}
\end{equation}
and $|\tilde w_{nj}|$ replaces $\tilde w_{nj}$ for the second. Two coordinates with different movement receive different masks through $\mu_i$, and therefore different gradients, even though all slot scores are still identical. Two coordinates with equal masks receive equal gradients. This is the property used in Section~\ref{sec:assign}. During warm-up, the slot scores also depend on $K$ and contribute a second gradient through $\tilde m$, which vanishes at $K=0$.

\pp{Optimization.}
During warm-up we use SGD with step size $5\times10^{-4}$ for the policy and $10^{-3}$ for $K$, and Adam with $10^{-2}$ for $f$, $\omega$, $T$ and $c_0$ and $2\times10^{-4}$ for the score parameters. We then divide $K$ once by its largest diagonal norm $\max_i\|K_{ii}\|_F$, with a floor of $10^{-9}$, and reset the sampling generator to 8675309. For the remaining updates we draw batches of 256 cached pairs uniformly with replacement. The layer uses $m$ and $w$ without centering. Adam updates the policy with step size $5\times10^{-4}$, and $K$ and the score parameters with $3\times10^{-7}$. Every 16 updates, a moving average of the policy, initialized after warm-up, moves 1.6\% toward the current weights. We evaluate the averaged policy after 12,484 such steps, with the final $K$ and slots.

\section{Scores for Slots and Omission}\label{app:score}
\pp{Column statistics.}
We arrange column $j$ of the table as a matrix $T_j\in\R^{2\times dH}$ whose two rows contain the weights on $w_j$ and on $|w_j|$. Its norm gives the strength $h_j$ of Eqs.~\eqref{eq:similar} and~\eqref{eq:score}, and its normalized second moments $c_j$ describe how the response is divided between direction and magnitude,
\begin{equation}
 C_j=T_jT_j^\top,\quad E_j=\max\big(\operatorname{tr}C_j,10^{-16}\big),\quad
 h_j=\tfrac12\log\frac{E_j}{\max_\ell E_\ell},\quad
 c_j=\frac{\operatorname{vec}(C_j)}{E_j}\in\R^4 .
 \label{eq:column}
\end{equation}
In the first quantity of Eq.~\eqref{eq:similar}, we divide each flattened row by the larger of its norm and $10^{-8}$. The squared norms $\|\bar k_i\|_2^2$ have a floor of $10^{-12}$.

\pp{Score for omission.}
A coordinate that conveys direction should be preferred to a related one that conveys only that something moved. We measure how close $c_i$ is to a reference profile $\kappa$ in which direction and magnitude contribute about equally,
\begin{equation}
 \rho_i=\theta_0\,\sigma\big(\theta_1-\theta_2\|c_i-\kappa\|_2^2\big).
 \label{eq:radial}
\end{equation}
The score for omission compares $\rho_i$ with its average $\bar\rho_i$ over related coordinates,
\begin{equation}
 L_{i\bot}=\theta_3+\theta_4\sum_{j}\pi_j^2+\frac1\tau\softplus\big(\tau(\bar\rho_i-\rho_i)\big),\qquad
 \bar\rho_i=\sum_j\softmax_j\!\big(\tau(F_{ij}+\eta\rho_j)\big)\rho_j,
 \label{eq:omit}
\end{equation}
where $F_{ij}=\tau(S_{ij}-1)+b\,h_j$, $\pi=\softmax(\tau h)$ and $\softplus(y)=\log(1+e^y)$. The first two terms are shared by all coordinates and act as a threshold, which depends on how concentrated the column norms are. The third term grows when related coordinates have a higher $\rho$ than coordinate $i$.

\pp{Parameters.}
The scores have twelve parameters, which are trained with the action loss and initialized for all datasets as
\begin{align*}
 (\tau,b,\theta_3,\theta_4,\theta_0,\theta_2,\theta_1,\eta)&=(8,\,0.6,\,-0.94,\,-0.75,\,2,\,16,\,4.5,\,0.25),\\
 \kappa&=(0.52,\,0,\,0,\,0.48).
\end{align*}
Ties in Eq.~\eqref{eq:assign} are resolved by the lowest index, with omission last. The method requires at least one retained coordinate after warm-up, and all 141 models satisfy this condition.

\pp{Gradients through discrete choices.}
Let $U$ be the matrix of one-hot choices in Eq.~\eqref{eq:assign} and $\Pi$ the row-wise softmax of $4L$, both with $d+1$ columns. We use the straight-through estimator \citep{gumbel}
\begin{equation}
 M=\big[\,U+\Pi-\sg(\Pi)\,\big]_{:,1:d},\qquad J=MM^\top,
 \label{eq:straight}
\end{equation}
where $\sg$ stops the gradient and the slice removes the column for omission. In the forward pass, $J_{ij}=1$ exactly when $i$ and $j$ share a slot. If the binary vector $\chi$ marks the retained coordinates whose change is at least 75\% of the largest, the subgoal mask is $m=\min(1,J\chi)$. Gradients therefore reach the scores and $K$ through the mask. The bilinear layer provides a second, direct path to $K$. Gradients do not pass through $\chi$, the sampling of windows, or the construction of the graph.

\section{Details of the Planning Stage}\label{app:graph}
\pp{Time scale.}
Navigation data often contain many small changes, while manipulation data can contain long pauses between large displacements. A target a few steps away can be useful for steering and almost stationary during a pause. We therefore estimate a time scale from the retained coordinates and use it for both training and planning. At time steps with 64 further steps in the first 80,000 rows, let $d_t=\|z_{t+1}-z_t\|_\infty$, and let $\nu$ be the median of the values of $d_t$ that exceed 0.002. We recompute $\nu$ whenever the cached pairs are refreshed, and use the final slots for the graph. Table~\ref{tab:scale} gives the resulting settings, through one rule for all datasets.

\begin{table}[H]
\caption{\textbf{Settings determined by the time scale $\nu$.} Lags and limits are in environment steps. Axes states whether all coordinates of a slot or a single one determine its cluster. The limit is the maximum number of actions for one subgoal.}
\label{tab:scale}
\centering\small\tspace
\begin{tabular}{@{}lccccccc@{}}
\toprule
Condition & Training lag & Graph lag & Clusters per slot & Axes & $r$ & $\alpha$ & Limit\\
\midrule
$\nu<0.05$ & 4 to 64 & 1 & 224 & All & 0.001 & 0.1 & 1\\
$0.05\leq\nu\leq1$ & Pause or 32 & 32 & 2 & One & 1 & 1 & 96\\
$\nu>1$ & Pause or 32 & 1 & 2 & One & 1 & 1 & 96\\
\bottomrule
\end{tabular}
\end{table}

In the first case, let $\bar d$ be the median of all $d_t$, including pauses, with a floor of $10^{-6}$. The training lag is $0.18/\bar d$, rounded and clipped to $[4,64]$. In the other cases, we look up to 96 steps ahead for the first arrival, defined as the end of a move larger than 0.05 that is followed by six steps no larger than 0.05, and use it as the target. If there is none, we use the observation 32 steps ahead or the last available observation of the trajectory, whichever comes first. Pairs with displacement at most $10^{-6}$ are excluded. The last training values of $r$ and $\alpha$ are used at test time.

\pp{Cluster centers.}
We draw up to 400,000 graph windows without replacement (seed 111). When one axis is used, we choose the coordinate $i$ of the slot with the largest empirical mean of $x_{t,i}x_{t+32,i}$ over valid time steps in the prefix. Let $N_{\max}$ be the maximum number of clusters, 224 or two. If the first 20,000 sampled rows contain at most $N_{\max}$ distinct values after projection, these become the cluster centers. Otherwise we fit $N_{\max}$ centers to a random subset of up to 20,000 observations, with k-means++ initialization and 15 Lloyd iterations, move each center to the nearest sampled point, and remove duplicates. Observations are assigned by Euclidean distance. The remaining coordinates of a cluster center take the mean of the observations assigned to it.

\pp{Transition rules.}
For each set $C$ of changing slots that is observed at least twice, we start with $B=C$. We rank the other slots by the $\ell_1$ distance between their distribution at the start of windows that change $C$ and their overall distribution, breaking ties by index. We add a slot if the product of the numbers of clusters over $B$ remains at most 32, and always keep $C$ itself. Let $N$ be the number of windows with this $C$ and starting values $q_B=b$. An outcome is counted only if the set of slots whose index changes is exactly $C$. We keep outcomes with count at least $\max(2,\,0.12N/N_{\max})$, and discard sets $C$ whose remaining count is below 2\% of the largest.

\pp{Solving for the values.}
Each row of $P$ sums to one or zero, so $\|\gamma P\|_\infty\leq\gamma<1$ and $I-\gamma P$ is invertible. Truncating the series in Eq.~\eqref{eq:succ} after $n$ terms gives an error of at most $\gamma^n/(1-\gamma)$ in every entry. The median graph has 224 latent states. For graphs with at most 1,024 latent states we factor the dense linear system. For larger graphs we accumulate the series through repeated products with $\gamma P$, using bit operations for large boards of binary slots. The largest graph, on Scene Noisy with seed 911, has 5,035,261,952 possible latent states. Its rules separate into groups of slots that do not interact, and we combine matrix exponentials over these groups to approximate the values without storing the whole matrix. The guarantee in Eq.~\eqref{eq:progress} applies to exact values, and a large graph need not separate in this way.

\pp{Subgoals from transitions.}
Ties in Eq.~\eqref{eq:route} are broken by the index of the next latent state and then by the order of the rules. The last transition uses the exact goal values for the slots that change, and earlier transitions use the cluster center of the next latent state. If a slot reaches its goal index before the last transition, we use each goal coordinate that lies within the 5th to 95th percentile range of the observed outcome, expanded by 0.12 on each side, and the observed median otherwise. Consecutive targets $y_{1}$ and $y_{2}$ for the same slots are merged when $(y_1-x)^\top(y_2-y_1)>0$ on the coordinates of those slots. The planner selects a new subgoal when the largest error on the coordinates of the current one falls below 0.24 or the subgoal expires. When there is no path, the subgoal is the goal value of the slot that contains the largest error among all retained coordinates.

\section{Proof of Theorem~\ref{thm:one}}\label{app:onegoal}
We write $h_A$ as a positive combination of the values $V_g$ for $g\in A$. Let $w=(I-\gamma P)h_A$. Outside $A$, conditioning on the first transition gives $h_A=\gamma Ph_A$, so $w=0$. On $A$, the chain has already arrived and $h_A=1$. Since $0\leq h_A\leq1$ everywhere and each row of $P$ sums to at most one,
\begin{equation}
 w_g=1-\gamma(Ph_A)_g\geq1-\gamma>0\qquad\text{for all } g\in A.
\end{equation}
Multiplying $w$ by $(I-\gamma P)^{-1}$ and using Eq.~\eqref{eq:succ} gives
\begin{equation}
 h_A=\sum_{g\in A}w_gV_g .
 \label{eq:combination}
\end{equation}

Suppose that successor routing chooses the same state $j^\star$ for every $g\in G$. Then $V_g(j^\star)\geq V_g(j)$ for every successor $j$ of $q$ and every $g\in G$, and the inequality is strict if $j$ precedes $j^\star$ in the order used to break ties. Both properties are preserved by the positive combination in Eq.~\eqref{eq:combination}, so ranking by $h_A$ also chooses $j^\star$ for every nonempty $A\subseteq G$.

Conversely, take $A=\{g\}$. Eq.~\eqref{eq:combination} becomes $h_{\{g\}}=w_gV_g$, and evaluating it at $g$ gives $w_g=1/V_g(g)>0$. Ranking by $h_{\{g\}}$ therefore agrees with successor routing for $g$. If the second statement holds, successor routing chooses the same state for every $g\in G$.\hfill$\square$

To check the first statement for $n$ acceptable latent states, we need only compare $n$ plans. The theorem then covers all $2^n-1$ nonempty subsets.

\section{Evaluation Protocol, Uncertainty and Cost}\label{app:eval}
\pp{Episodes.}
We use OGBench 1.2.1, Gymnasium 1.4.0 and MuJoCo 4.0.1. The training seeds are 907, 911 and 919. For task $k\in\{1,\dots,5\}$, the reset seeds are $730000+100k+j$ for $j=0,\dots,14$. The three models of a dataset are evaluated on the same initial states. Given policy outputs $\ell$ before the final $\tanh$, the executed action is $\clip_{[-1,1]}(\tanh(1.05\ell)+\epsilon)$, where $\epsilon$ is Gaussian noise with standard deviation 0.04 for each component, drawn from a generator initialized with the reset seed. An episode succeeds if the simulator signals success at least once before the episode ends. Time limits range from 200 to 4,000 actions.

\pp{Uncertainty over initial states.}
Some datasets share an environment and its goals. We group the 705 combinations of model and task by their ordered lists of 15 initial observations and goals, which gives 110 distinct lists. In each of 20,000 draws, we resample 15 indices with replacement within each list and apply them to every combination that shares it. The 2.5th and 97.5th percentiles of the overall success rate are 72.2\% and 73.9\% (random seed 57793). This interval holds the trained models, tasks and datasets fixed. It does not account for retraining or for new environments.

\pp{Agreement between training seeds.}
Each of the 3,525 combinations of dataset, task and initial state is evaluated with three models. All three succeed in 2,072 combinations, two in 624, one in 259 and none in 570. On HumanoidMaze Giant Navigate, where one model never succeeds, the outcomes differ in 74 of 75 combinations.

\pp{Computational cost.}
Each model is trained on one GPU. The median time over 141 models is 376 seconds, including loading, training, graph construction and export. The median is 392 seconds for 101 models on A16 GPUs and 368 seconds for 39 models on Quadro RTX 8000 GPUs, and the single model on an A100 takes 201 seconds. Datasets were not balanced across hardware. These times exclude queueing, evaluation and the solution of Eq.~\eqref{eq:succ} for each goal. For evaluation we export a compact policy that keeps the full observation and restricts the subgoal inputs and both axes of $K$ to the retained coordinates. On up to 2,048 subgoals from the dataset per model, its actions differ from those of the full policy by less than $6.9\times10^{-6}$.

\section{Comparison with Published Methods}\label{app:external}
For each method, we average its published means over the datasets it covers and compute the NTS mean on the same subset (Table~\ref{tab:overlap}). The subsets differ, so a high average on one subset need not imply a high average across all 47 datasets. Table~\ref{tab:matrix} gives the individual results.

\begin{table}[H]
\caption{\textbf{Average success (\%) over the datasets covered by each method.} The difference is NTS minus the published average in percentage points, computed before rounding. Wins counts the datasets on which NTS has the higher mean. A plus sign denotes test-time graph search.}
\label{tab:overlap}\tabstart
\begin{tabular*}{\linewidth}{@{\extracolsep{\fill}}lrrrrrl@{}}
\toprule Method & Datasets & Published & NTS & Difference & Wins & Source\\
\midrule
\inputtable tables/overlap.tex
\bottomrule
\end{tabular*}
\end{table}

\pp{Sources.}
We use Tables 2 and 5 of \citet{og}, Table 4 of \citet{ttgs}, Table 1 of \citet{gas}, Tables 1 and 6 of \citet{bgp} and Tables 1, 6 and 8 of \citet{cta}. We use the reported means at their original precision and did not rerun these methods. They can differ from our experiments in access to state variables, training budget, checkpoint selection, goal sampling, number of seeds and initial states. The gap between HIQL and HIQL$^+$ in Table~\ref{tab:overlap} reflects different datasets as well as test-time search. GCIQL$^+$ and QRL$^+$ appear only in Table~\ref{tab:overlap}. Including them does not change the number of datasets on which NTS has the highest mean.

\pp{The 95\% criterion.}
Bold entries in Table~\ref{tab:matrix} are relative to the best mean in the row. On AntMaze Medium Stitch, for example, the best mean is 98.1\%, and the NTS mean of 93.3\% passes the threshold of 93.2\%. The criterion is not a statistical test of equivalence.

\section{Success Counts}\label{app:counts}
Table~\ref{tab:families} summarizes the results by environment, and Table~\ref{tab:counts} gives the number of successful episodes for every dataset and training seed.

\begin{table}[H]
\caption{\textbf{Success by environment.} The columns for the training seeds give success rates (\%). SD is the standard deviation over the three seeds in percentage points.}
\label{tab:families}\tabstart
\begin{tabular*}{\linewidth}{@{\extracolsep{\fill}}lrrrrrrrr@{}}
\toprule Environment & Datasets & Episodes & Successes & Seed 907 & Seed 911 & Seed 919 & Mean & SD\\
\midrule
\inputtable tables/families.tex
\midrule
All & 47 & 10,575 & 7,723 & 73.3 & 74.0 & 71.7 & 73.0 & 1.2\\
\bottomrule
\end{tabular*}
\end{table}

\begin{table}[H]
\caption{\textbf{Successful episodes by dataset.} Columns for the training seeds are out of 75, and totals are out of 225. Mean and SD are in percent and percentage points. Split counts the combinations of task and initial state, out of 75, on which the three models disagree.}
\label{tab:counts}
\centering\tspace
\fontsize{8.5}{9.2}\selectfont\setlength{\tabcolsep}{1pt}
\begin{tabular*}{\linewidth}{@{\extracolsep{\fill}}llrrrrrrr@{}}
\toprule
Environment & Dataset & 907 & 911 & 919 & Total & Mean & SD & Split\\
\midrule
\inputtable tables/counts.tex
\midrule
All & & 2,585 & 2,610 & 2,528 & 7,723 & 73.0 & 1.2 & 883\\
\bottomrule
\end{tabular*}
\end{table}

\section{Repeated Evaluation and Worked Examples}\label{app:checks}
\pp{Repeated evaluation.}
We evaluated the same 24 models on eight datasets twice more. The first repeat uses the original reset seeds, and we verified that all 1,800 initial observations and goals match. The second uses new reset seeds $1291000+100k+j$. All results in the main text use the original evaluation.

\begin{table}[H]
\caption{\textbf{Successful episodes under repeated evaluation,} out of 225 per dataset. Gained and lost count episodes of the repeat whose outcome changed from the original with the same initial state and goal.}
\label{tab:repeat}\tabstart
\begin{tabular*}{\linewidth}{@{\extracolsep{\fill}}lrrrrr@{}}
\toprule Dataset & Original & Repeat & New initial states & Gained & Lost\\
\midrule
\inputtable tables/repeats.tex
\midrule
Total & 1,374 & 1,385 & 1,403 & 90 & 79\\
Success (\%) & 76.3 & 76.9 & 77.9 & &\\
\bottomrule
\end{tabular*}
\end{table}

With the same initial states, 169 episodes change outcome, for a net gain of 11 successes. We used PyTorch 2.10.0 and NumPy 2.4.6 originally and PyTorch 2.12.0 on CPU and NumPy 2.4.2 for the repeats. The simulator and benchmark versions stayed fixed. We could not identify the cause.

\pp{Values in Figure~\ref{fig:planning}c.}
With the latent states ordered as 00, 01, 10, 11, the transition counts on Cube Double Play are
\[
 \begin{pmatrix}
 0&11086&10540&0\\
 11457&0&0&12088\\
 10862&0&0&11613\\
 0&11578&11221&0
 \end{pmatrix}.
\]
They are identical for all three models. With 11 as the goal, the four values in Eq.~\eqref{eq:succ} are 8.1994, 8.4514, 8.4546 and 9.1994. The values exceed one because the chain can visit the goal repeatedly.

\pp{Transitions in Figure~\ref{fig:puzzle}.}
We encode the start and end of every one-step window in which the latent state changes, and count each ordered pair of boards. For each of the 288 rules, the counts of the pairs that match it add up to the count of the rule. We then apply every rule to all boards that satisfy its preconditions, and compare the resulting transitions with the observed pairs. Shortest paths use unit length per transition. The longest shortest path has nine transitions with and without the five additional ones. This calculation concerns the graph and does not evaluate the policy.

\section{Reward-based Tasks}\label{app:reward}
\pp{Data.}
We use the ten state-based datasets of \citet[Tables 2 and 3]{fql}. The first five in Table~\ref{tab:reward} contain Navigate trajectories and the other five Play trajectories. OGBench 1.1.0 assigns rewards to the training transitions of each task. Its relabeling procedure has access to the simulator state, whereas our planners receive only the observations and the resulting scalars. All tasks of a dataset share the three models from the goal-conditioned experiments, which were trained for 200,000 updates. There is no online fine-tuning or checkpoint selection.

\pp{Reward model.}
For observations $x_i$ with rewards $r_i$ and latent states $q(x_i)$, the coefficients in Eq.~\eqref{eq:rewardfit} minimize
\begin{equation}
 \sum_i\Big(r_i-\beta_0-\sum_k\beta_{k,q_k(x_i)}\Big)^2+\sum_{k,c}\beta_{kc}^2 .
\end{equation}
The penalty resolves the ambiguity of constant offsets between slots. The planner also needs a continuous target for the latent state at which it stops. For cluster $c$ of slot $k$, we average $z^k(x_i)$ over the observations with $q_k(x_i)=c$ that attain the highest reward within this set, and use the cluster center if there are none. The targets of different slots can come from different observations. NTS-G instead averages complete observations that attain the highest reward in the entire dataset, before computing the latent state.

\pp{Solving and executing.}
We initialize $V(q)=\hat r(q)/(1-\gamma)$ and iterate Eq.~\eqref{eq:rewardvalue} until the largest change falls below $10^{-10}$. Ties are resolved in favor of staying, and then by the order of the latent states. Every resulting policy reaches a latent state at which it stays, from every node of the graph, and the largest residual of Eq.~\eqref{eq:rewardvalue} is below $3\times10^{-11}$. The graph treats transitions as deterministic and lets the agent collect the same reward indefinitely by staying, whereas real episodes end at success or at the time limit. When staying is optimal, the subgoal corrects the slot with the largest remaining error, as in Section~\ref{sec:execute}.

\begin{table}[H]
\caption{\textbf{What the graph can represent.} The time limit is in environment steps. Two numbers of latent states indicate that the three models differ. $R^2$ is the fit of the reward model on the training data, averaged over tasks and seeds. The last column counts tasks, out of five, for which some training transition attains the highest possible reward of zero.}
\label{tab:rewardfit}\tabstart
\begin{tabular*}{\linewidth}{@{\extracolsep{\fill}}lrrrrr@{}}
\toprule Dataset & Time limit & Training rows & Latent states & $R^2$ & Reward of zero\\
\midrule
\inputtable tables/reward-fit.tex
\bottomrule
\end{tabular*}
\end{table}

On Cube Double, the reward depends on whether each cube lies within a small region around its target, and two observations in the same latent state can have different rewards. On Puzzle, each button is a slot with discrete values, and the additive model captures almost all of the variation. On Puzzle $4\times4$, no training transition reaches a reward of zero in four of the five tasks, yet NTS-R succeeds in 97.7\% of episodes.

\pp{Evaluation.}
An episode ends at the first success or at the time limit, and its return is the sum of the rewards until then. Two failures of equal length can therefore have different returns on manipulation tasks. For task $t\in\{1,\dots,5\}$ and offset $j\in\{0,\dots,49\}$, the reset seed is $9{,}530{,}000+1000\,i+100\,t+j$, where the dataset index $i$ is 8, 9, 5, 10, 11, 12, 2, 3, 4 and 13 in the order of Table~\ref{tab:reward}. The action noise uses the same seed. Both variants and all three training seeds use the same 2,500 combinations, which differ from those in Table~\ref{tab:matrix}, and we verified that their initial observations match. We also reproduced 20 action sequences in a separate process.

\begin{table}[H]
\caption{\textbf{NTS-R minus NTS-G on the same initial states.} Differences in success are in percentage points. Each interval is a percentile interval from 10,000 draws that resample the 50 initial states within each task and keep both variants and all three models together. The intervals hold the trained models and tasks fixed and are not adjusted for multiple comparisons.}
\label{tab:rewarddelta}\tabstart
\begin{tabular*}{\linewidth}{@{\extracolsep{\fill}}lrrrr@{}}
\toprule
& \multicolumn{2}{c}{Success} & \multicolumn{2}{c}{Episode return}\\
\cmidrule(lr){2-3}\cmidrule(l){4-5}
Dataset & Difference & 95\% interval & Difference & 95\% interval\\
\midrule
\inputtable tables/reward-delta.tex
\bottomrule
\end{tabular*}
\end{table}

\pp{How the two variants differ.}
In 129 of the 150 combinations of task and training seed, NTS-R has only one latent state in which it chooses to stay. In 108 cases, that state matches the goal NTS-G infers. Even then, the planners can take different routes and choose different continuous targets within the final state. Our comparison measures both effects together. In 3,594 of 7,500 episodes (47.9\%, counting each model separately), NTS-R starts with a transition whose estimated reward falls below the best immediate reward available, including the option to stay.

\pp{Published results.}
FQL averages eight seeds and evaluations of 50 episodes after 800,000, 900,000 and 1,000,000 updates \citep{fql}. We match its datasets, tasks, OGBench release and success metric. The training budgets, checkpoint averaging, software dependencies and initial states differ. Averaging the ten rounded dataset means gives the 43.8\% we report for FQL. Averaging the 50 rounded task means gives 43.6\%.

FAC averages eight seeds after 1,000,000 updates, with 25 episodes per evaluation. Its hyperparameters are selected on one task of each dataset and reused for the other four \citep{fac}. The results of floq average three seeds after 2,000,000 updates \citep{floq}. We report its default configuration, which fixes the number of flow steps and the width of the initial noise across datasets. When these are chosen for each dataset, its mean rises from 56\% to 59\%, and the comparison with NTS has the same sign on every dataset. The floq study also lists higher FQL results than the original on AntMaze Giant and HumanoidMaze Large, for an FQL mean of 46\%. We use the values from the FQL paper.

\begin{table}[H]
\caption{\textbf{Results on all 50 reward-based tasks.} Entries are means and standard deviations over training seeds. Results for FQL are from Table 3 of \citet{fql}, those for floq from Table 2 of \citet{floq} (default configuration, spread as published), and those for FAC from Table 3 of \citet{fac}.}
\label{tab:rewardfull}
\centering\tspace
\fontsize{8}{9.2}\selectfont\setlength{\tabcolsep}{2pt}
\begin{tabular*}{\linewidth}{@{\extracolsep{\fill}}lcrrrrrrr@{}}
\toprule
& & \multicolumn{5}{c}{Success (\%)} & \multicolumn{2}{c}{Episode return}\\
\cmidrule(lr){3-7}\cmidrule(l){8-9}
Dataset & Task & FQL & floq & FAC & NTS-G & NTS-R & NTS-G & NTS-R\\
\midrule
\inputtable tables/reward-full.tex
\bottomrule
\end{tabular*}
\end{table}

\end{document}